\PassOptionsToPackage{table}{xcolor}
\documentclass{article}
\usepackage{vispo}

\usepackage{times}
\usepackage{soul}
\usepackage{url}
\usepackage[hidelinks]{hyperref}
\usepackage[utf8]{inputenc}
\usepackage[small]{caption}
\usepackage{graphicx}
\usepackage{amsmath}
\usepackage{amsthm}
\usepackage{booktabs}
\usepackage{algorithm}
\usepackage{algpseudocode} %
\usepackage[switch]{lineno}

\usepackage[T1]{fontenc}
\usepackage{amssymb,mathtools,bm}
\usepackage{xcolor,array,tabularx,multirow}
\usepackage{float,placeins,listings,capt-of,pifont}
\usepackage{xurl,xspace,enumitem}
\usepackage[breakable,skins]{tcolorbox}
\usepackage[nameinlink,noabbrev]{cleveref}
\newcolumntype{Y}{>{\raggedright\arraybackslash}X}
\newcolumntype{P}[1]{>{\raggedright\arraybackslash}p{#1}}
\DeclareRobustCommand{\citep}[1]{\cite{#1}}
\DeclareRobustCommand{\citet}[1]{\citeauthor{#1}~\shortcite{#1}}
\usepackage{etoolbox}
\robustify\cite
\robustify\shortcite
\robustify\citeauthor
\robustify\citeyear
\DeclareRobustCommand{\rev}[1]{#1}
\definecolor{revision}{RGB}{0,0,0}
\definecolor{vsblue}{HTML}{2F6B9A}
\definecolor{vsteal}{HTML}{2A9D8F}
\definecolor{vstableheader}{HTML}{D9E2F3}
\definecolor{vstablegroup}{HTML}{DCE6F1}
\definecolor{vsmath}{HTML}{DDEBF7}
\definecolor{vsgeneral}{HTML}{DFF2EA}
\definecolor{vsrobust}{HTML}{FCE4D6}
\definecolor{vsproprietary}{HTML}{EADCF2}
\definecolor{vsbase}{HTML}{DCE6F1}
\definecolor{vsgeneralmodels}{HTML}{FFF2CC}
\definecolor{vsreason}{HTML}{E2F0D9}
\definecolor{vsverifier}{HTML}{FCE4D6}
\definecolor{vsoursgroup}{HTML}{BDD7EE}
\definecolor{vsours}{HTML}{D6EAF8}
\definecolor{vsgain}{HTML}{00A651}

\providecommand{\support}{\ifmmode\text{\textsc{Support}}\else\textsc{Support}\xspace\fi}
\providecommand{\insufficient}{\ifmmode\text{\textsc{Insufficient}}\else\textsc{Insufficient}\xspace\fi}
\providecommand{\contradict}{\ifmmode\text{\textsc{Contradict}}\else\textsc{Contradict}\xspace\fi}
\providecommand{\toolcall}{\ifmmode\mathtt{tool\_call}\else\texttt{tool\_call}\xspace\fi}
\providecommand{\analysisreg}{\ifmmode\mathtt{analysis}\else\texttt{analysis}\xspace\fi}
\providecommand{\statereg}{\ifmmode\mathtt{state}\else\texttt{state}\xspace\fi}
\providecommand{\explainreg}{\ifmmode\mathtt{explain}\else\texttt{explain}\xspace\fi}
\providecommand{\ind}{\mathbb{I}}

\crefname{algorithm}{algorithm}{algorithms}
\Crefname{algorithm}{Algorithm}{Algorithms}
\makeatletter
\def\theHALG@line{\thealgorithm.\arabic{ALG@line}}
\@ifundefined{Gread@transgrouptrue}{}{%
  \AddToHook{cmd/svg@input/before}[vispo-svg-transparency]{%
    \let\Gread@transgrouptrue\Gread@transgroupfalse}}
\makeatother
\ifdefined\pdfsuppresswarningpagegroup\pdfsuppresswarningpagegroup=1\fi

\title{\textsc{VISPO}: Verification-State-Aware Policy Optimization for Reliable Multimodal Reasoning}

\author{
Yanhui Zhang$^{1}$,
Yuchen Zhang$^{1}$,
Yue Zhuo$^{1}$,
Cangqi Zhou$^{1,\dagger}$ \\
$^{1}$Nanjing University of Science and Technology \\
{\normalfont\ttfamily cqzhou@njust.edu.cn}
}

\begin{document}
\maketitle
\raggedbottom

\begin{abstract}

Reinforcement learning with verifiable rewards is crucial for enhancing the complex reasoning capabilities of multimodal language models. However, existing paradigms primarily rely on outcome supervision, providing sparse guidance for intermediate reasoning and lacking reliable verification signals to mitigate hallucination propagation. To address these limitations, we propose \textbf{VISPO}, Verification-State-Aware Policy Optimization, which trains an agentic verifier to acquire evidence through tool interactions, perform evidence-grounded verification across support, insufficient, and contradict states, and generate verification explanations. Moreover, VISPO introduces region-level advantage redistribution to enable state-aware credit assignment and alleviate credit misalignment. We construct a dual-agent pipeline that mines hard examples, verifies reasoning steps with tools, and filters trajectories to produce FGMV for step-level verifier supervision. Building upon VISPO, we further propose VISPO-R, a synergistic multimodal reasoning framework that leverages iterative verifier feedback via verification-aware hierarchical advantage assignment. Extensive experiments show that VISPO-R consistently improves Qwen3-VL backbones, achieving average relative improvements of \textbf{13.6\%}, \textbf{5.6\%}, and \textbf{10.3\%} on mathematical reasoning, general reasoning, and hallucination benchmarks.

\end{abstract}

\section{Introduction}
Reinforcement learning with verifiable rewards improves the reasoning capabilities of multimodal large language models, extending group-relative optimization to visual tasks \citep{shao2024deepseekmath,huang2025visionr1,shen2025vlmr1}. Yet a misread chart legend or unsupported visual assumption can propagate through subsequent steps into a fluent but incorrect solution. Final-answer supervision alone cannot determine whether the underlying evidence was examined or intermediate reasoning was valid.

\begin{figure*}[t]
  \centering
\includegraphics[width=\textwidth,height=0.78\textheight,keepaspectratio]{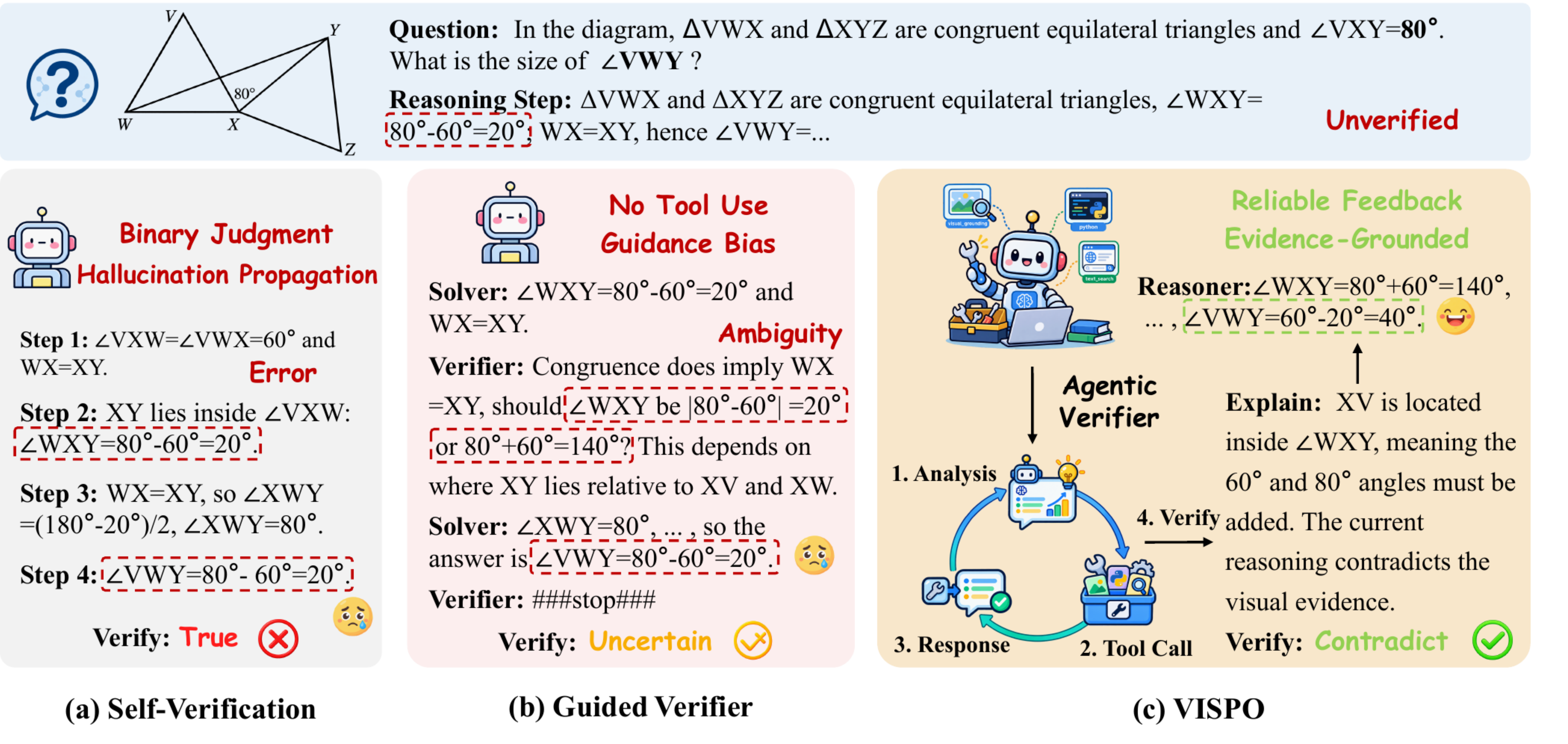}
  \caption{\textbf{Comparison among self-verification, Guided Verifier and VISPO.} (a) Self-verification propagates hallucination through a binary judgment. (b) Guided Verifier provides tool-free feedback but remains susceptible to guidance bias. (c) VISPO actively gathers multimodal evidence through tools and returns reliable feedback.}
  \label{fig:motivation}
\end{figure*}

Self-verification and reward modeling offer a promising way to improve reasoning beyond final-answer supervision \citep{liu2025rise,han2025pasr,du2025mmprm}. As illustrated in Figure~\ref{fig:motivation}, Self-Verification may reuse the reasoner's erroneous step and reinforce it through a forced binary judgment, thereby causing hallucination propagation. Guided Verifier can provide textual feedback, but without active tool use it remains susceptible to guidance bias and lacks an explicit mechanism for acquiring additional evidence \citep{sun2026guided}. These advances leave an open question: how should verification states guide credit assignment within verifier-generated trajectories and across the reasoner's iterative steps?

To address these challenges, we propose VISPO, Verifica-\\tion-State-Aware Policy Optimization, which trains an agentic verifier for evidence-grounded \support, \insufficient and \contradict judgments with explanatory feedback. Its region-level advantage redistribution favors reliable regions in positive-advantage rollouts and concentrates penalties on weaker regions in negative-advantage rollouts. To train the verifier, we develop a dual-agent data construction pipeline that mines challenging multimodal examples to construct the Fine-Grained Multimodal Verification (FGMV) dataset. Building on this verifier, VISPO-R freezes its parameters and learns iterative reasoning through verification-aware hierarchical advantage assignment: trajectory-level signals retain outcome supervision, while step-local signals provide fine-grained credit assignment for intermediate reasoning steps.

In summary, our contributions are as follows:

\begin{itemize}
    \item We propose VISPO, Verification-State-Aware Policy Optimization, which trains an agentic verifier to perform evidence-grounded three-state verification and generate reliable feedback. VISPO introduces region-level advantage redistribution to alleviate credit misalignment.
    \item We construct a dual-agent pipeline for step-level multimodal verification. On mined hard examples, the verifier uses tool observations to generate three-state judgments and evidence-grounded explanations that guide subsequent reasoning. Protocol validation and rejection sampling yield FGMV for verifier training.
    \item Building upon VISPO, we propose VISPO-R, a synergistic multimodal reasoning framework that leverages verifier feedback via hierarchical advantage assignment, combining trajectory-level and step-local advantages for reasoning refinement. Experiments across both Qwen3-VL model scales demonstrate average relative gains of \textbf{13.6\%}, \textbf{5.6\%}, and \textbf{10.3\%} on mathematical reasoning, general reasoning, and hallucination benchmarks.
\end{itemize}

\section{Related Work}

\paragraph{Multimodal Reasoning with Reinforcement Learning.}
GRPO and its variants have established outcome-based optimization for mathematical reasoning \citep{shao2024deepseekmath}.  Vision-R1, R1-VL, MM-Eureka, R1-Onevision and OpenVLThinker extend this paradigm to multimodal tasks through rule-based rewards and self-improvement \citep{huang2025visionr1,zhang2025r1vl,meng2025mmeureka,yang2025r1onevision,deng2025openvlthinker}.  Unlike these solver-oriented methods, VISPO focuses on training an agentic verifier that performs state-aware verification, while VISPO-R integrates the VISPO-trained verifier into a synergistic reasoner training framework and inference process.

\paragraph{Self-Verification and Multimodal Reward Models.}
Self-verification and reward modeling provide supervision beyond final-answer correctness \citep{liu2025rise,han2025pasr,qiu2026adpo}. However, self-verification may reinforce erroneous visual interpretations, while tool-free feedback may lack the external evidence needed to identify and correct such errors. Process reward models provide intermediate scores, and agentic reward models such as ARM-Thinker and TIM-PRM enable tool-based evidence acquisition \citep{wang2025visualprm,ding2026armthinker,kuang2025timprm}. However, these approaches do not jointly address verification-aware policy optimization and fine-grained credit assignment for iterative reasoning. VISPO learns a dedicated three-state verifier with sign-aware regional credit redistribution. VISPO-R further exploits frozen verifier feedback through hierarchical advantage assignment for iterative reasoning improvement.
\paragraph{\rev{Verification Signals for Credit Assignment.}}
\rev{Critic-V uses DPO-trained natural-language critiques as later reasoner prompts. MMC critiques MCTS-derived complete candidates before revision and URSA's PS-GRPO applies a fixed penalty after thresholded PRM-score drops \citep{zhang2025criticv,liu2025mmc,luo2025ursa}. VISPO redistributes evidence-grounded credit across verifier-response regions, while VISPO-R uses verifier-state changes for feedback before the next reasoning step and combines step-local with trajectory-level advantages.}

\section{Method}
\label{sec:method}
\begin{figure*}[t]
  \centering
\includegraphics[width=\textwidth,height=0.78\textheight,keepaspectratio]{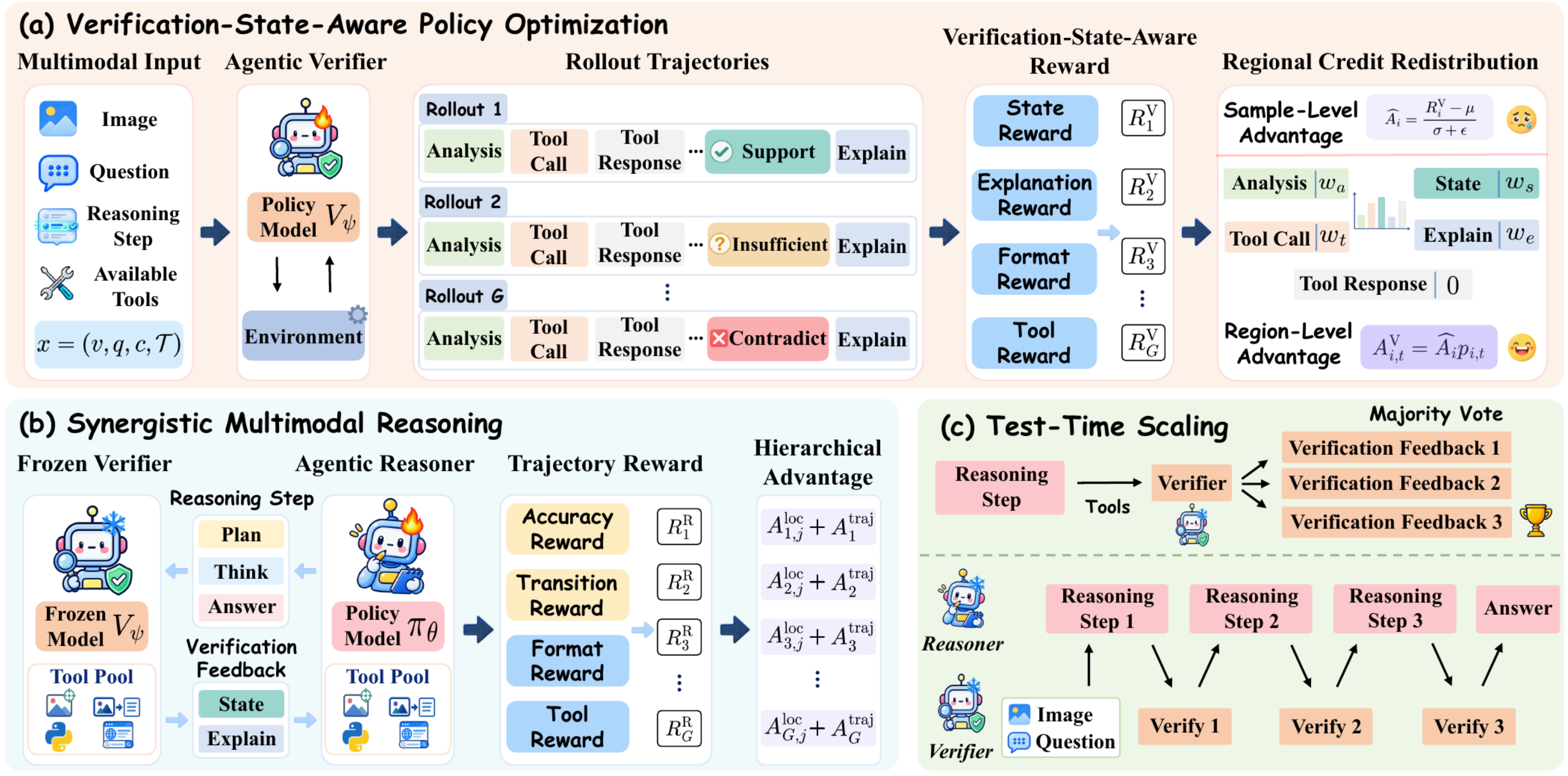}
  \caption{\textbf{Schematic diagram of the VISPO and VISPO-R frameworks.}  \textbf{(a) Verification-State-Aware policy optimization:} the agentic verifier generates state-aware verification trajectories, receives verification-state-aware reward and redistributes regional advantage while masking tool responses. \textbf{(b) Synergistic multimodal reasoning:} the reasoner learns from hierarchical trajectory-level and step-local advantages, guided by state-aware feedback from a frozen verifier. \textbf{(c) Test-time scaling:} the reasoner iteratively revises its reasoning based on verification feedback.}
  \label{fig:framework}
\end{figure*}
Section~\ref{sec:problem} formalizes how the verifier evaluates each reasoning step and how the reasoner responds to feedback. Section~\ref{sec:data} describes how two agents construct FGMV by collecting step-level verification trajectories on challenging multimodal examples. Section~\ref{sec:verifier-training} introduces VISPO, which trains the verifier with state-aware rewards and redistributes credit across trajectory regions. Section~\ref{sec:reasoner-training} presents VISPO-R, which uses feedback from the frozen verifier to train the reasoner by combining trajectory-level and step-local advantages.

\subsection{Problem Formulation}
\label{sec:problem}
Given an image $v$, a question $q$, a proposed step $c$ and tools $\mathcal T$, the verifier $V_\psi$ evaluates $x=(v,q,c,\mathcal T)$. At interaction $i$, it generates analysis $l_i$ and action $a_i$ from $x$ and the history $u_{<i}$. The environment returns $o_i$, completing $u_i=(l_i,a_i,o_i)$. After $k\le K$ interactions $u_{1:k}=(u_1,\ldots,u_k)$, the verifier returns a state $z$ and an evidence-based explanation $e$. With $g=(z,e)$, the joint probability of $y=(u_{1:k},g)$ is
\begin{equation}
\begin{aligned}
p_\psi(y\mid x)&=p_\psi(g\mid x,u_{1:k})\\
&\quad\times\prod_{i=1}^k p_\psi(l_i,a_i\mid x,u_{<i})
P_{\rm env}(o_i\mid x,a_i).
\end{aligned}
\label{eq:verifier-output-factorization}
\end{equation}
The policy update covers verifier-generated analysis, actions, and judgments. Tool observations are masked.

\support requires a correct final answer and valid reasoning. An incorrect answer or a decisive reasoning error warrants \contradict. If the solution is incomplete or evidence is missing and no such error is established, the verifier returns \insufficient.

At turn $j$, the reasoner $\pi_\theta$ conditions on the image, question, prior steps and latest feedback $g_{j-1}$, with $g_0=\varnothing$. For a tool call, the reasoner generates a prefix $d_j^{\rm pre}$, observes the result and completes $d_j=d_j^{\rm pre}\oplus d_j^{\rm post}$. It generates plans and direct answers in one pass. The frozen verifier independently checks the step and returns $g_j=(z_j,e_j)$. The reasoner revises its solution until the verifier supports the final answer or the interaction budget runs out.

\subsection{\rev{Dual-Agent Construction Pipeline}}
\label{sec:data}

\paragraph{\rev{Overview and Motivation.}}\rev{Binary labels provide sparse supervision for learning what evidence to acquire and how to provide feedback. To obtain supervision, we develop a dual-agent pipeline that turns hard multimodal examples into FGMV, a step-level dataset for training agentic verifiers. The pipeline preserves each accepted interaction as an ordered trajectory of verifier analysis, executable tool calls, real tool observations, verification states, and evidence-grounded explanations.}

\paragraph{\rev{Dual-Agent Verification Data Generation.}}\rev{The pipeline first mines hard multimodal examples from curated sources, then uses two interacting agents to generate reasoning trajectories. The Reasoner, primarily Qwen3-VL-8B-Instruct~\citep{bai2025qwen3vl}, generates reasoning steps conditioned on the input, interaction history, and verifier feedback. The Verifier, primarily GPT-5.5~\citep{openai2026gpt55}, checks each step using executable tools and returns a state--explanation pair. Finally, protocol validation and rejection sampling filter the trajectories, yielding full action--observation demonstrations for verifier SFT and verified instances for online verifier RL. These complementary signals supervise both evidence acquisition and the distinction between unresolved uncertainty and invalid reasoning.}

\subsection{VISPO: Verification-State-Aware Policy Optimization}
\label{sec:verifier-training}

\paragraph{Verification-State-Aware Reward Design.}
During online training, the verifier accuracy reward for rollout $i$ is
\begin{equation}
 R_{i,\mathrm{acc}}^{\mathrm{V}}
 =\lambda_{\mathrm{s}}R_{i,\mathrm{state}}+\lambda_{\mathrm{e}} R_{i,\mathrm{explain}},
 \label{eq:main-verifier-accuracy}
\end{equation}
where $R_{i,\mathrm{state}}=\ind[\hat z_i=z_i^*]$, $\hat z_i$ is the predicted state and $z_i^*$ is the reference state. $R_{i,\mathrm{explain}}\in[0,1]$ is the numerical score for explanation correctness, evidence grounding and corrective usefulness. The uncapped reward combines the three rewards as
\begin{equation}
 \bar R_i^{\mathrm{V}}=\lambda_{\mathrm{acc}}^{\mathrm{V}} R_{i,\mathrm{acc}}^{\mathrm{V}}+\lambda_{\mathrm{fmt}} R_{i,\mathrm{fmt}}+\lambda_{\mathrm{tool}} R_{i,\mathrm{tool}},
 \label{eq:main-verifier-reward}
\end{equation}
where $R_i^{\mathrm{V}}=\min\{\bar R_i^{\mathrm{V}},R_{i,\mathrm{c}}\}+R_{i,\mathrm{len}}$, $R_{i,\mathrm{c}}$ denotes a reward cap that limits the contribution of unreliable trajectories and $R_{i,\mathrm{len}}$ is a piecewise-linear overlength penalty.
\paragraph{Regional Credit Redistribution.}
For the $G$ verifier rollouts sampled for the same input, let $R_i^{\mathrm{V}}$ denote the final reward of rollout $i$. Using the group mean $\mu$ and standard deviation $\sigma$, we compute
\begin{equation}
\widehat A_i
=
\frac{R_i^{\mathrm{V}}-\mu}{\sigma+\epsilon}.
\label{eq:main-verifier-advantage}
\end{equation}
Let $M^{(s)}_{i,t}$ denote the content-token mask of semantic region $s$, with $n_{i,s}=\sum_{t} M^{(s)}_{i,t}$ and $L_i=\sum_t m_{i,t}$. The masks are disjoint and satisfy $M^{(s)}_{i,t}\leq m_{i,t}$: generated XML tags are treated as actor tokens, while tool observations have $m_{i,t}=0$. Each region is assigned a priority coefficient $\alpha_s$ and a sign-aware quality weight $w_{i,s}$. With other factors fixed, positive advantages allocate more credit to higher-quality regions, whereas negative advantages emphasize lower-quality regions. Under regional length weighting, the token allocation is defined as
\begin{equation}
p_{i,t}
=
(1-\rho)
\frac{\sum_s\alpha_s w_{i,s}M^{(s)}_{i,t}}
{\sum_s\alpha_s w_{i,s}n_{i,s}}
+
\rho\frac{m_{i,t}}{L_i},
\label{eq:main-verifier-token-probability}
\end{equation}
where $\rho=0.2$ preserves a uniform baseline over all actor tokens. When the denominator is zero, we use $p_{i,t}=\frac{m_{i,t}}{L_i}$. The token-level advantage is computed as
\begin{equation}
A_{i,t}^{\mathrm{V}}=\widehat A_i p_{i,t}.
\label{eq:main-verifier-credit}
\end{equation}
This formulation performs fixed-total, sign-aware regional reweighting while assigning zero credit to environment observations.

\paragraph{VISPO Objective.}
Let $H_{i,t}^{\mathrm{V}}=x_i\oplus y_{i,<t}$ contain the input, preceding verifier actions and tool observations. The importance ratio is
\begin{equation}
r_{i,t}(\psi)
=
\frac{
V_\psi(y_{i,t}\mid H_{i,t}^{\mathrm{V}})
}{
V_{\psi_{\mathrm{old}}}(y_{i,t}\mid H_{i,t}^{\mathrm{V}})
}.
\label{eq:main-verifier-ratio}
\end{equation}
With $\bar r_{i,t}(\psi)=\operatorname{clip}\!\left(r_{i,t}(\psi),1-\varepsilon_{\mathrm{low}},1+\varepsilon_{\mathrm{high}}\right)$, we maximize
\begin{equation}
\begin{aligned}
&\mathcal L^{\mathrm{VISPO}}(\psi)
= \mathbb E\!\Biggl[\frac{1}{G}\sum_{i=1}^{G}
\Biggl\{\sum_{t\in\mathcal I_i^{\mathrm V}}
\min\!\Bigl(r_{i,t}(\psi)A_{i,t}^{\mathrm V},\\
&\qquad\qquad \bar r_{i,t}(\psi)A_{i,t}^{\mathrm V}\Bigr)
-\beta D_{\mathrm{KL}}^{\mathrm V}(V_\psi\|V_{\mathrm{ref}})
\Biggr\}\Biggr],
\end{aligned}
\label{eq:main-verifier-loss}
\end{equation}
where $\mathcal I_i^{\mathrm{V}}=\{t:m_{i,t}=1\}$ indexes the tokens generated by the verifier, excluding tool observations.

\subsection{VISPO-R: Synergistic Multimodal Reasoning}
\label{sec:reasoner-training}

\paragraph{Frozen-Verifier Training.}
VISPO-R initializes the reasoner by SFT on tool-use and feedback-conditioned demonstrations. Frozen judgments $g_j=(z_j,e_j)$ serve two roles: explanations guide subsequent generation, while states supply transition rewards and step-local credit.
\paragraph{Trajectory Reward.}
The reasoner reward for rollout $i$ combines final-answer accuracy, format, tool use and verifi-\\cation-state transitions, with $\lambda_{\mathrm{st}}=0.1$:
\begin{equation}
\bar R_i^{\mathrm{R}}=\lambda_{\mathrm{acc}}^{\mathrm{R}} R_{i,\mathrm{acc}}^{\mathrm{R}}+\lambda_{\mathrm{fmt}}R_{i,\mathrm{fmt}}+\lambda_{\mathrm{tool}}R_{i,\mathrm{tool}}+\lambda_{\mathrm{st}}R_{i,\mathrm{st}}.
\label{eq:main-reasoner-reward}
\end{equation}
For $N_i\geq 1$ judgments, we use the following state scores.\\
$\Phi(\text{Contradict})=0,\ \Phi(\text{Insufficient})=0.5,\ \Phi(\text{Support})=1$.
\begin{equation}
R_{i,\mathrm{st}}
=
\frac{
\left[
S_{i,\mathrm{st}}
\right]_+
}{\sqrt{N_i}}
-
\left[
-S_{i,\mathrm{st}}
\right]_+,
\label{eq:main-state-transition-reward}
\end{equation}
\begin{equation}
S_{i,\mathrm{st}}
=
\Phi(z_{i,N_i})-
\sum_{j=1}^{N_i}
\left[
\Phi(z_{i,j-1})-\Phi(z_{i,j})
\right]_+ ,
\label{eq:cumulative-regression}
\end{equation}
where $[\Delta\Phi]_+=\max(\Delta\Phi,0)$ and $\Phi(z_{i,0})=0$. The final reward is $R_i^{\mathrm{R}}=\min\{\bar R_i^{\mathrm{R}},R_{i,\mathrm{c}}\}+R_{i,\mathrm{len}}$. The state transition reward penalizes cumulative regressions and applies length normalization only to positive progress.
\paragraph{Verification-Aware Hierarchical Advantage Assignment.}
We combine trajectory-level advantages, which reflect reasoning outcomes, with local verification advantages for step-wise credit assignment. The local verification signal is derived from state transitions: $r_{i,j}^{\mathrm{loc}}=\Phi(z_{i,j})-\Phi(z_{i,j-1})$. We set $r_{i,1}^{\mathrm{loc}}=\Phi(z_{i,1})$ for the initial verification state. We normalize trajectory rewards within each group and local state transition scores within each rollout:
\begin{equation}
 A_i^{\mathrm{traj}}=\frac{R_i^{\mathrm{R}}-\mu^{\mathrm{traj}}}{\sigma^{\mathrm{traj}}+\epsilon},
 \label{eq:main-trajectory-advantage}
\end{equation}
\begin{equation}
 A_{i,j}^{\mathrm{loc}}=\frac{r_{i,j}^{\mathrm{loc}}-\mu_i^{\mathrm{loc}}}{\sigma_i^{\mathrm{loc}}+\epsilon}.
 \label{eq:main-local-step-advantage}
\end{equation}
The combined advantage for actor token $t$ weights the trajectory-level signal and the local verification signal of its generating step $j(t)$:
\begin{equation}
 A_{i,t}^{\mathrm{R}}=\alpha A_i^{\mathrm{traj}}+(1-\alpha)A_{i,j(t)}^{\mathrm{loc}}.
 \label{eq:main-reasoner-step-credit}
\end{equation}
Local credit affects only the corresponding step. Observations and verifier outputs are masked. \rev{Under the current VISPO-R objective, a correct tool call receives negative credit if the combined advantage for its reasoning step is negative. The tool-use reward can partially offset a negative step-level advantage through its contribution to the trajectory-level advantage. If the combined advantage is nonnegative, no token in the step receives negative credit.}

\section{Experiments}
\label{sec:evaluation-main}
\begin{table*}[t]
\centering
\small
\setlength{\tabcolsep}{2pt}
\renewcommand{\arraystretch}{0.94}
\begin{tabular*}{\linewidth}{@{\extracolsep{\fill}}l*{8}{c}@{}}

\toprule
\multirow{3}{*}{\textbf{Model}} &
\multicolumn{4}{c}{\textbf{Mathematical Reasoning}} &
\multicolumn{2}{c}{\textbf{General Reasoning}} &
\multicolumn{1}{c}{\textbf{Hallucination}} &
{\textbf{Overall}} \\
\cmidrule(lr){2-5}\cmidrule(lr){6-7}\cmidrule(lr){8-8}\cmidrule(lr){9-9}
 & {MathVerse} & {MathVista} & {MathVision} & {WeMath} & {MMMU} & {MMStar} & {HallBench} & {Avg.} \\
\midrule

\rowcolor{vsproprietary}
\multicolumn{9}{c}{\textbf{Proprietary Models}} \\
\midrule
GPT-4o-20240513 & 50.2 & 63.8 & 30.4 & 63.3 & 69.1 & 64.7 & 55.0 & 56.6 \\
Claude 3.5 Sonnet & 47.8 & 67.7 & 33.5 & 61.7 & 68.3 & 65.1 & 55.5 & 57.1 \\
GPT-5 mini & 36.5 & 59.6 & 46.6 & 51.4 & 67.9 & 61.3 & 55.9 & 54.2 \\

\midrule
\rowcolor{vsgeneralmodels}
\multicolumn{9}{c}{\textbf{Open-source General Models}} \\
\midrule
Gemma-3-27B & 34.0 & 59.8 & 39.8 & 37.9 & 64.9 & 53.7 & 46.9 & 48.1\\
Qwen2.5-VL-7B & 49.2 & 68.2 & 25.1 & 30.9 & 58.6 & 63.9 & 52.9 & 49.8 \\
Qwen3-VL-4B & 46.8 & 73.7 & 36.5 & 49.4 & 67.4 & 68.2 & 62.5 & 57.8 \\
Qwen3-VL-8B & 56.4 & 76.0 & 43.7 & 52.9 & 69.6 & 70.9 & 65.1 & 62.1 \\
\midrule
\rowcolor{vsreason}
\multicolumn{9}{c}{\textbf{Multimodal Reasoning Models}} \\
\midrule
R1-VL-7B & 52.2 & 74.3 & 28.2 & 42.8 & 52.3 & 66.2 & 57.2 & 53.3 \\
R1-Onevision-7B & 46.4 & 64.1 & 29.9 & 61.8 & 54.3 & 54.1 & 65.6 & 53.7 \\
OpenVLThinker-7B & 50.3 & 72.3 & 25.9 & \underline{64.1} & 58.4 & 61.9 & 69.1 & 57.4 \\
VAPO-Thinker-7B & 53.3 & 75.6 & 31.9 & 43.6 & 60.2 & 63.0 & 57.4 & 55.0 \\
VLM-CapCurriculum-8B & 47.5 & 75.9 & 41.8 & 56.1 & 68.3 & 73.1 & 55.9 & 59.8 \\
\midrule
\rowcolor{vsoursgroup}
\multicolumn{9}{c}{\textbf{Ours}} \\
\midrule
\rev{VISPO-7B} & \rev{52.7} & \rev{75.6} & \rev{35.3}
& \rev{49.4} & \rev{62.6} & \rev{66.7} & \rev{55.4} & \rev{56.8} \\
\rev{VISPO-R-7B} & \rev{56.8} & \rev{76.4} & \rev{38.6}
& \rev{54.9} & \rev{65.7} & \rev{69.3} & \rev{59.2} & \rev{60.1} \\

\rev{VISPO-4B} & \rev{53.2} & \rev{75.8} & \rev{39.8}
& \rev{55.1} & \rev{71.0} & \rev{71.2} & \rev{64.2} & \rev{61.5} \\
VISPO-R-4B & 56.7 & 77.4 & 42.1 & 57.8 & 69.6 & \underline{73.5} & 67.9 & 63.6 \\

\rev{VISPO-8B} & \rev{\underline{60.5}} & \rev{\underline{78.5}}
& \rev{\underline{47.0}} & \rev{61.1} & \rev{\underline{72.6}}
& \rev{73.4} & \rev{\underline{69.6}} & \rev{\underline{66.1}} \\
VISPO-R-8B & \textbf{63.4} & \textbf{79.6} & \textbf{48.2} & \textbf{64.8} & \textbf{73.8} & \textbf{74.6} & \textbf{72.9} & \textbf{68.2} \\

\bottomrule
\end{tabular*}
\setlength{\abovecaptionskip}{4pt}
\caption{\textbf{Results on seven multimodal benchmarks.} Best and second-best results are shown in \textbf{bold} and \underline{underlined}. Avg. is the unweighted mean across all seven benchmarks. HallBench abbreviates HallusionBench.}
\label{tab:main-results}
\end{table*}

\begin{table*}[t]
\centering
\setlength{\abovecaptionskip}{2.5pt}
\setlength{\tabcolsep}{1.5pt}
\renewcommand{\arraystretch}{1.08}
\footnotesize

\begin{tabularx}{\linewidth}{
@{}
>{\raggedright\arraybackslash}p{0.37\linewidth}
>{\centering\arraybackslash}p{0.112\linewidth}
>{\centering\arraybackslash}p{0.115\linewidth}
>{\centering\arraybackslash}p{0.115\linewidth}
>{\centering\arraybackslash}p{0.092\linewidth}
>{\centering\arraybackslash}p{0.092\linewidth}
>{\centering\arraybackslash}p{0.07\linewidth}
@{}
}

\toprule
\textbf{Reasoner (+ Verifier)}
& \textbf{MathVerse}
& \textbf{MathVista}
& \textbf{MathVision}
& \textbf{WeMath}
& \textbf{MMStar}
& \textbf{Avg.} \\
\midrule
\multicolumn{7}{c}{\textbf{Reasoner-Only Baselines}} \\
\midrule
Qwen3-VL-4B 
& 46.8 & 73.7 & 36.5 & 49.4 & 68.2 & 54.9 \\
Qwen3-VL-4B-GRPO 
& 51.9 & 75.1 & 39.0 & 52.1 & 70.0 & 57.6 \\
Qwen3-VL-8B 
& 56.4 & 76.0 & 43.7 & 52.9 & 70.9 & 60.0 \\
Qwen3-VL-8B-GRPO 
& 59.7 & 77.8 & 47.5 & 55.8 & 72.7 & 62.7 \\
\midrule
\multicolumn{7}{c}{\textbf{Verifier-Synergistic Inference without Reasoner Training}} \\
\midrule
Qwen3-VL-4B + Qwen3-VL-4B 
& 47.3 & 73.9 & 37.2 & 50.0 & 68.5 & 55.4 \\
\rev{Qwen3-VL-4B + Qwen3-VL-4B-GRPO}
& \rev{50.9} & \rev{74.5} & \rev{39.1} & \rev{53.2} & \rev{70.4} & \rev{57.6} \\
Qwen3-VL-4B + VISPO-4B 
& 53.2 & 75.8 & 39.8 & 55.1 & 71.2 & 59.0 \\
Qwen3-VL-8B + Qwen3-VL-8B 
& 57.1 & 76.6 & 44.0 & 54.0 & 71.7 & 60.7 \\
\rev{Qwen3-VL-8B + Qwen3-VL-8B-GRPO}
& \rev{58.0} & \rev{77.1} & \rev{46.8} & \rev{55.8} & \rev{72.8} & \rev{62.1} \\
Qwen3-VL-8B + VISPO-8B 
& 60.5 & 78.5 & 47.0 & 61.1 & 73.4 & 64.1  \\
\midrule
\multicolumn{7}{c}{\textbf{Trained Reasoners with Frozen GRPO or VISPO Verifiers}} \\
\midrule
\rev{Qwen3-4B-GRPO + Qwen3-4B-GRPO*}
& \rev{54.0} & \rev{76.7} & \rev{39.9} & \rev{55.5} & \rev{70.9} & \rev{59.4} \\
\rev{Qwen3-8B-GRPO + Qwen3-8B-GRPO*}
& \rev{61.0} & \rev{78.4} & \rev{47.9} & \rev{61.2} & \rev{73.0} & \rev{64.3} \\
\rev{VISPO-R-4B + Qwen3-4B-GRPO*}
& \rev{54.8} & \rev{76.9} & \rev{41.2} & \rev{56.7} & \rev{72.9} & \rev{60.5} \\
\rev{VISPO-R-8B + Qwen3-8B-GRPO*}
& \rev{62.7} & \rev{79.0} & \rev{47.8} & \rev{61.9} & \rev{73.5} & \rev{65.0} \\
Qwen3-4B-GRPO + VISPO-4B*
& 55.1 & 76.7 & 41.1 & 56.6 & 72.5 & 60.4 \\
Qwen3-8B-GRPO + VISPO-8B*
& 62.3 & 79.1 & 47.9 & 62.7 & 73.9 & 65.2 \\

\textbf{VISPO-R-4B + VISPO-4B (Ours)}
& 56.7 & 77.4 & 42.1 & 57.8 & 73.5 & 61.5\\
\textbf{VISPO-R-8B + VISPO-8B (Ours)}
& \textbf{63.4} & \textbf{79.6} & \textbf{48.2} & \textbf{64.8} & \textbf{74.6} & \textbf{66.1} \\
\bottomrule
\end{tabularx}
\caption{\textbf{VISPO-synergistic inference and further gains from VISPO-R training.} Best reported results are \textbf{bolded}. * marks abbreviated names: Qwen3-4B/8B refers to Qwen3-VL-4B/8B.}
\label{tab:vispo-multibench-complementarity}
\end{table*}

\subsection{Experimental Setup}
\paragraph{Benchmarks and Baselines.}
We evaluate on MathVerse, MathVista, MathVision, WeMath, MMMU, MMStar and HallusionBench, covering mathematical reasoning, general reasoning, and hallucination \citep{zhang2024mathverse,lu2023mathvista,wang2024mathvision,qiao2024wemath,yue2024mmmu,chen2024mmstar,guan2024hallusionbench}. The primary VISPO and VISPO-R experiments use Qwen3-VL-4B-Instruct and Qwen3-VL-8B-Instruct as backbones; additional 7B comparisons use Qwen2.5-VL-7B, as specified with the corresponding results. Table~\ref{tab:main-results} includes Gemma-3-27B, Qwen2.5-VL-7B and Qwen3-VL-4B/8B as open-source general baselines \citep{gemmateam2025gemma3,bai2025qwen25vl,bai2025qwen3vl}. Proprietary baselines are GPT-4o, Claude 3.5 Sonnet and GPT-5 mini \citep{openai2024gpt4o,anthropic2024claude35,openai2025gpt5}. We further compare with outcome-supervised GRPO \citep{shao2024deepseekmath}, multimodal reward models \citep{wang2025visualprm,du2025mmprm,ding2026armthinker,sun2026guided} and five multimodal reasoning models \citep{zhang2025r1vl,yang2025r1onevision,deng2025openvlthinker,tian2025vapo,wu2026vlmcapcurriculum}.

\paragraph{Implementation Details.}
During verifier training, the SFT stage uses 2.5K synthetic examples, after which VISPO further optimizes on 7K synthetic examples from FGMV. To construct VISPO-R, we freeze the verifier and train the reasoner with SFT on 4K synthetic examples, followed by RL on 10K multimodal reasoning examples. At inference time, the VISPO-R reasoner iteratively revises each reasoning step based on verifier feedback, aggregating three verifier judgments by vote count with ties resolved by mean state-token log-likelihood.

\begin{table*}[!t]
\centering
\begin{minipage}[t]{0.37\linewidth}
\vspace{0pt}
\normalsize
\textbf{VISPO improves reasoning with reliable verification.}
Table~\ref{tab:verifier-results} compares reward models paired with a fixed Qwen3-VL-8B reasoner using respective integration strategies. VISPO consistently improves performance across all four benchmarks: VISPO-4B achieves a 63.1 average, while VISPO-8B reaches 64.8 and outperforms VisualPRM-8B, MM-PRM-8B, and ARM-Thinker-7B by 3.9, 3.3, and 2.7 points. These gains support the effectiveness of reliable verification under a fixed reasoner.
\end{minipage}\hfill
\begin{minipage}[t]{0.60\linewidth}
\vspace{0pt}
\setlength{\abovecaptionskip}{2.5pt}
\centering
\setlength{\tabcolsep}{1.2pt}
\renewcommand{\arraystretch}{1.00}
\begin{tabularx}{\linewidth}{@{}>{\raggedright\arraybackslash}p{0.25\linewidth}>{\hsize=1.13\hsize\linewidth=\hsize\centering\arraybackslash}X>{\hsize=1.19\hsize\linewidth=\hsize\centering\arraybackslash}X>{\hsize=1.02\hsize\linewidth=\hsize\centering\arraybackslash}X>{\hsize=0.89\hsize\linewidth=\hsize\centering\arraybackslash}X>{\hsize=0.77\hsize\linewidth=\hsize\centering\arraybackslash}X@{}}
\toprule
\textbf{Verifier} & \textbf{MathVista} & \textbf{\scalebox{0.94}{MathVision}} & \textbf{WeMath} & \textbf{MMMU} & \textbf{Avg.} \\
\midrule
Qwen3-VL-4B  & 76.1 & 43.9 & 53.1 & 69.7 & 60.7 \\
Qwen3-VL-8B  & 76.6 & 44.0 & 54.0 & 70.3 & 61.2 \\
VisualPRM-8B  & 76.3 & 43.9 & 53.5 & 69.8 & 60.9 \\
MM-PRM-8B  & 76.5 & 44.1 & 55.4 & 70.1 & 61.5 \\
ARM-Thinker-7B  & 77.0 & 44.6 & 56.2 & 70.4 & 62.1 \\
\midrule
\addlinespace[1pt]
VISPO-4B & 77.8 & 45.3 & 58.2 & 71.0 & 63.1 \\
\addlinespace[1pt]

VISPO-8B & \textbf{78.5} & \textbf{47.0} & \textbf{61.1} & \textbf{72.6} & \textbf{64.8} \\
\bottomrule
\end{tabularx}
\begingroup
\captionof{table}{\textbf{Comparison of reward models with a fixed Qwen3-VL-8B reasoner.}  Best results are \textbf{bolded}.}
\label{tab:verifier-results}
\endgroup
\end{minipage}
\end{table*}

\subsection{Main Results}
\paragraph{\rev{VISPO and VISPO-R deliver consistent gains across multimodal reasoning benchmarks.}}
\rev{Across the seven benchmarks in Table~\ref{tab:main-results}, VISPO improves mean accuracy over Qwen3-VL by 3.7 points at 4B and 4.0 at 8B. VISPO-R further raises the average to 63.6 and 68.2, gains of 5.8 and 6.1 points over the corresponding backbones. VISPO-R improves over VISPO on six of seven benchmarks at 4B and all seven at 8B; VISPO-R-8B ranks first on all seven among the models compared. On Qwen2.5-VL-7B, VISPO and VISPO-R raise the average from 49.8 to 56.8 and 60.1, respectively (+7.0 and +10.3 points).}

\paragraph{\rev{VISPO outperforms GRPO for verification, and VISPO-R yields further gains.}}
\rev{Table~\ref{tab:vispo-multibench-complementarity} provides controlled comparisons that isolate verifier and reasoner contributions. With the reasoner fixed, replacing same-backbone self-verification with a GRPO-trained verifier raises five-benchmark average accuracy from 55.4 to 57.6 at 4B and from 60.7 to 62.1 at 8B; using VISPO instead further increases it to 59.0 and 64.1, outperforming the GRPO verifier by 1.4 and 2.0 points. Relative to self-verification, VISPO yields gains of 3.6 and 3.4 points. With the verifier fixed, VISPO-R-trained reasoners outperform GRPO-trained reasoners with either the Qwen3-GRPO verifier (60.5 vs. 59.4 at 4B; 65.0 vs. 64.3 at 8B) or the VISPO verifier (61.5 vs. 60.4; 66.1 vs. 65.2). The full VISPO-R + VISPO combination also exceeds the matched GRPO reasoner + GRPO verifier by 2.1 and 1.8 points. These results show that VISPO improves on GRPO-based verification and that VISPO-R training adds gains under matched verifier conditions.}

\subsection{Analysis}

\begin{figure*}[!t]
  \centering
  \begin{minipage}[t]{0.49\textwidth}
    \centering
\includegraphics[width=\linewidth,height=0.78\textheight,keepaspectratio]{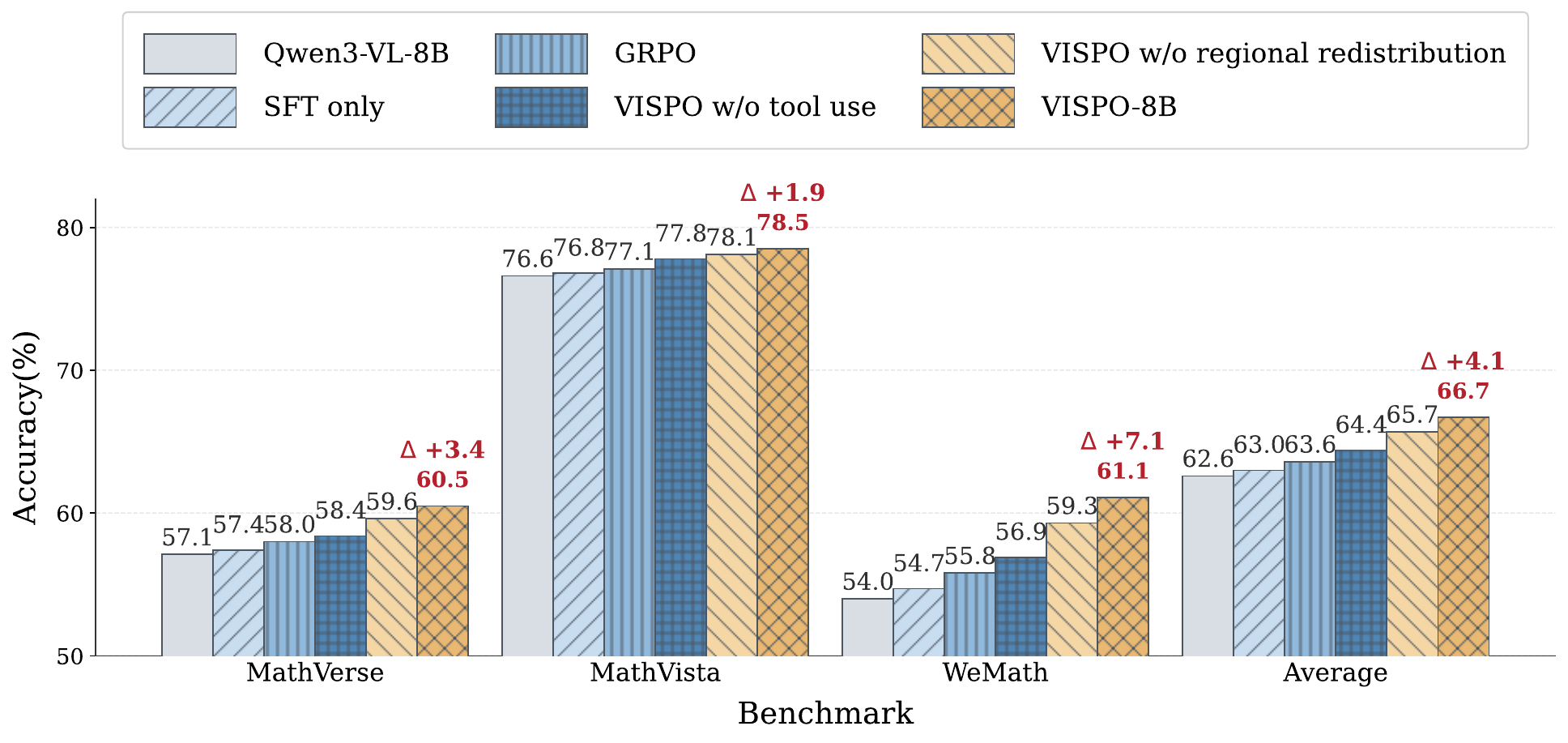}
    \normalsize
    \captionof{figure}{VISPO-8B verifier training ablations.}
    \label{fig:vispo-training-ablation}
  \end{minipage}
  \hfill
  \begin{minipage}[t]{0.49\textwidth}
    \centering
\includegraphics[width=\linewidth,height=0.78\textheight,keepaspectratio]{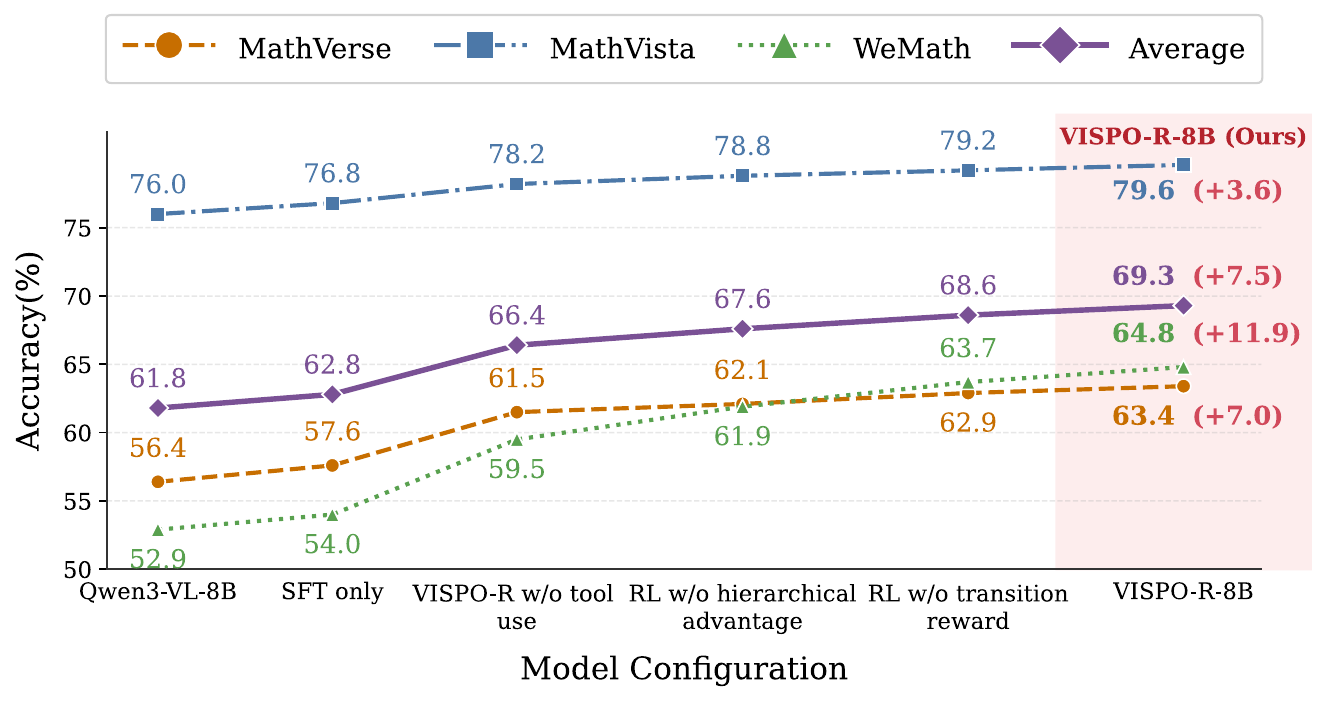}
    \normalsize
    \captionof{figure}{VISPO-R-8B component ablations.}
    \label{fig:vispo-mr-ablation}
  \end{minipage}
\end{figure*}

\paragraph{Regional credit redistribution and tool augmentation enhance verifier training.}
Using a fixed Qwen3-VL-8B reasoner, Figure~\ref{fig:vispo-training-ablation} reports average accuracy of 62.6 (self-verification), 63.0 (SFT), 63.6 (GRPO) and 66.7 (VISPO-8B). Removing tool use or regional redistribution reduces it to 64.4 and 65.7, supporting the contribution of regional credit redistribution and tool augmentation.

\paragraph{\rev{VISPO improves across RL baselines and backbone families.}}
\rev{To test transfer to InternVL3-8B~\citep{zhu2025internvl3}, we compare VISPO with DAPO~\citep{yu2025dapo} and GSPO~\citep{zheng2025gspo} across three backbones while fixing the reasoner, verifier initialization, and inference budget for trained variants (Table~\ref{tab:rl-verifier-baselines}). VISPO achieves the highest five-benchmark average for each backbone: 59.0\% on Qwen3-VL-4B, 64.1\% on Qwen3-VL-8B, and 56.5\% on InternVL3-8B. These scores exceed DAPO by 0.7, 1.1, and 3.7 points and GSPO by 0.5, 0.7, and 1.6 points, respectively; on InternVL3-8B, VISPO also outperforms GSPO on all five benchmarks.}

\begin{table*}[t]
\centering
\setlength{\tabcolsep}{4pt}
\renewcommand{\arraystretch}{1.05}
\small
\begin{tabularx}{\textwidth}{@{}l*{6}{>{\centering\arraybackslash}X}@{}}
\toprule
\rev{\textbf{Verifier}} & \rev{\textbf{MathVerse}} & \rev{\textbf{MathVista}} & \rev{\textbf{MathVision}} & \rev{\textbf{WeMath}} & \rev{\textbf{MMStar}} & \rev{\textbf{Avg.}} \\
\midrule
\rev{InternVL3-8B} & \rev{40.8} & \rev{72.0} & \rev{30.2} & \rev{39.8} & \rev{69.2} & \rev{50.4} \\
\rev{InternVL3-8B-GRPO} & \rev{42.3} & \rev{72.4} & \rev{30.5} & \rev{41.6} & \rev{69.7} & \rev{51.3} \\
\rev{InternVL3-8B-DAPO} & \rev{44.0} & \rev{73.6} & \rev{32.2} & \rev{44.1} & \rev{70.1} & \rev{52.8} \\
\rev{InternVL3-8B-GSPO} & \rev{47.0} & \rev{74.1} & \rev{34.9} & \rev{47.9} & \rev{70.6} & \rev{54.9} \\
\rev{InternVL3-8B-VISPO} & \rev{\textbf{49.3}} & \rev{\textbf{75.0}} & \rev{\textbf{36.7}} & \rev{\textbf{50.2}} & \rev{\textbf{71.5}} & \rev{\textbf{56.5}} \\
\midrule
\rev{Qwen3-VL-4B} & \rev{47.3} & \rev{73.9} & \rev{37.2} & \rev{50.0} & \rev{68.5} & \rev{55.4} \\
\rev{Qwen3-VL-4B-GRPO} & \rev{50.9} & \rev{74.5} & \rev{39.1} & \rev{53.2} & \rev{70.4} & \rev{57.6} \\
\rev{Qwen3-VL-4B-DAPO} & \rev{51.8} & \rev{75.4} & \rev{39.3} & \rev{54.1} & \rev{70.9} & \rev{58.3} \\
\rev{Qwen3-VL-4B-GSPO} & \rev{52.6} & \rev{75.5} & \rev{39.6} & \rev{54.5} & \rev{70.3} & \rev{58.5} \\
\rev{Qwen3-VL-4B-VISPO} & \rev{\textbf{53.2}} & \rev{\textbf{75.8}} & \rev{\textbf{39.8}} & \rev{\textbf{55.1}} & \rev{\textbf{71.2}} & \rev{\textbf{59.0}} \\
\midrule

\rev{Qwen3-VL-8B} & \rev{57.1} & \rev{76.6} & \rev{44.0} & \rev{54.0} & \rev{71.7} & \rev{60.7} \\
\rev{Qwen3-VL-8B-GRPO} & \rev{58.0} & \rev{77.1} & \rev{46.8} & \rev{55.8} & \rev{72.8} & \rev{62.1} \\
\rev{Qwen3-VL-8B-DAPO} & \rev{59.4} & \rev{78.2} & \rev{46.5} & \rev{57.8} & \rev{73.1} & \rev{63.0} \\
\rev{Qwen3-VL-8B-GSPO} & \rev{60.1} & \rev{78.1} & \rev{\textbf{47.2}} & \rev{58.5} & \rev{73.1} & \rev{63.4} \\
\rev{Qwen3-VL-8B-VISPO} & \rev{\textbf{60.5}} & \rev{\textbf{78.5}} & \rev{47.0} & \rev{\textbf{61.1}} & \rev{\textbf{73.4}} & \rev{\textbf{64.1}} \\
\bottomrule
\end{tabularx}
\setlength{\abovecaptionskip}{4pt}
\caption{\rev{\textbf{Verifier-side RL baselines using corresponding backbone models as fixed reasoners.} Best results within each backbone are \textbf{bolded}.}}
\label{tab:rl-verifier-baselines}
\end{table*}

\paragraph{Hierarchical advantage assignment and tool use strengthen VISPO-R.}
Figure~\ref{fig:vispo-mr-ablation} shows that full VISPO-R-8B leads on MathVerse, MathVista and WeMath, averaging 69.3 compared with 61.8 for the backbone and 62.8 after SFT. The \emph{VISPO-R w/o tool use} variant averages 66.4, while RL without hierarchical advantages or the transition reward achieves 67.6 and 68.6, respectively. These component ablations verify that the VISPO-R framework benefits from the joint integration of tool use, hierarchical advantage assignment, and transition reward, with each component contributing beyond the corresponding reduced variants.

\par\medskip
\noindent\begin{minipage}{\linewidth}
\centering
\footnotesize
\setlength{\tabcolsep}{2pt}
\renewcommand{\arraystretch}{1.12}
\begin{tabular*}{\linewidth}{@{\extracolsep{\fill}}l*{6}{c}@{}}
\toprule
\multirow{2}{*}{\textbf{Benchmark}} &
\multicolumn{2}{c}{\textbf{1 sample}} &
\multicolumn{2}{c}{\textbf{3 (default)}} &
\multicolumn{2}{c}{\textbf{5 samples}} \\
\cmidrule(lr){2-3}\cmidrule(lr){4-5}\cmidrule(lr){6-7}
& Acc. & $\Delta\uparrow$ & Acc. & $\Delta\uparrow$ & Acc. & $\Delta\uparrow$ \\
\midrule
MathVerse  & 62.6 & 0.0 & 63.4 & 0.8 & 63.6 & 1.0 \\
MathVision & 47.7 & 0.0 & 48.2 & 0.5 & 48.3 & 0.6 \\
MMStar     & 73.9 & 0.0 & 74.6 & 0.7 & 74.7 & 0.8 \\
WeMath     & 63.7 & 0.0 & 64.8 & 1.1 & 65.0 & 1.3 \\
\midrule
Time (s) & \multicolumn{2}{c}{5.7} & \multicolumn{2}{c}{15.9} & \multicolumn{2}{c}{28.6} \\
\bottomrule
\end{tabular*}
\setlength{\abovecaptionskip}{4pt}
\captionof{table}{\textbf{Effect of test-time verifier sampling.} $\Delta$ is the change in accuracy (percentage points) relative to one sample. Time is the mean end-to-end inference time per example.}
\label{tab:verifier-sampling}
\end{minipage}\par

\paragraph{Test-time verifier sampling.}

With the VISPO-R-8B reasoner frozen, we aggregate sampled verifier judgments by vote count. Table~\ref{tab:verifier-sampling} shows that three samples improve accuracy by up to 1.1 percentage points over one sample across all four benchmarks. Increasing to five samples adds only up to 0.2 points while raising end-to-end inference time from 15.9 to 28.6 seconds per example. We use three samples for the main results, balancing accuracy gains against inference cost.

\section{Conclusion}
We introduce VISPO, which trains an agentic verifier to perform evidence-grounded three-state verification with region-level advantage redistribution. VISPO-R leverages iterative verifier feedback via verification-aware hierarchical advantage assignment for reasoning refinement. VISPO-R improves Qwen3-VL backbones across seven benchmarks at both model scales and yields further gains over GRPO-trained reasoners paired with the same verifier. Component ablations support tool use and verification-aware optimization, while verifier evaluation and HallusionBench gains indicate more reliable verification and improved hallucination robustness. Future work will target lower tool dependence and verification latency, alongside broader applications.

\section*{Use of AI}
We used GPT-5.5 to generate synthetic FGMV samples, help interpret results, refine code, search the literature, and edit the manuscript. We manually checked the samples for consistency, inspected and tested the code, and verified references against the original sources. We independently verified the conclusions and take responsibility for the manuscript and accompanying materials.

\bibliographystyle{named}
\bibliography{references}

\end{document}